\documentclass[sigconf,nonacm]{aamas}

\usepackage{placeins}
\usepackage{balance}
\usepackage{multirow}
\usepackage{subcaption}
\usepackage{graphicx}
\usepackage{dblfloatfix}
\usepackage{float}

\setcopyright{none}

\makeatletter
\newcommand{\dapr@appendauthor}[1]{\g@addto@macro\@currentauthors{\quad\@gobble#1}}
\patchcmd{\@mkauthors@iii}
  {\g@addto@macro\@currentauthors}
  {\dapr@appendauthor}
  {}{\PackageError{DAPR}{Unable to format the author list}{}}
\renewcommand{\@ACM@checkaffil}{%
  \if@ACM@instpresent\else
    \ClassWarningNoLine{aamas}{No institution present for an affiliation}%
  \fi}
\makeatother

\title[Density-Aware Policy Adaptation]{Density-Aware Policy Adaptation for Reference-Guided Whole-Body Loco-Manipulation}

\author{Feifan Liu}
\author{Yongyan Wen}
\author{Peng Liu}
\author{Siyuan Li}
\affiliation{\institution{Harbin Institute of Technology}}

\begin{abstract}
Whole-body loco-manipulation represents a core capability of embodied agents, particularly for humanoid robots across diverse real-world applications. Existing approaches that leverage human–object interaction (HOI) data as motion priors or references primarily rely on observed human and object motions, while physical object properties that are critical to manipulation, such as density, are typically not directly observable from the data. When object density varies, the control policy must adapt to the resulting interaction dynamics, while the original HOI reference may become incompatible with the changed physical conditions. To address these challenges, we propose DAPR, a density-aware policy adaptation framework for reference-guided whole-body loco-manipulation. DAPR first infers object density online from recent interaction history and leverages the inferred density to condition a reference-guided base policy. The framework then learns body-region-wise reference reliance from counterfactual rollouts to guide a residual policy in selectively adapting whole-body behavior. Experiments across multiple HOI tasks and densities show that DAPR outperforms recent humanoid control baselines, domain randomization, and the oracle density-conditioned policy. Overall, these results demonstrate the benefit of jointly adapting whole-body behavior and body-region-wise reference reliance.
\end{abstract}


\newcommand{\BibTeX}{\rm B\kern-.05em{\sc i\kern-.025em b}\kern-.08em\TeX}

\begin{document}

\pagestyle{empty}
\maketitle
\thispagestyle{empty} 

\section{Introduction}

Whole-body loco-manipulation enables embodied agents to coordinate locomotion and manipulation \cite{ferrari2017humanoid,murooka2021locomanip}. 
For humanoid robots, this capability enables them to perform
 human--object interaction (HOI) tasks in which whole-body motion and object motion are physically coupled through contact, such as lifting, carrying, and dragging objects \cite{wang2023physhoi,cao2026weave}. 
Motion-capture HOI data provide rich examples of coordinated human and object motion, making them a natural source of supervision for learning whole-body interaction skills \cite{taheri2020grab,li2023omomo,lu2025humoto}. 
An HOI trajectory serves as an HOI reference, which is used to specify the desired time-varying human and object motion for a controller to follow \cite{ze2025twist,liang2026interreal}. 
Existing methods typically leverage HOI data either to learn motion priors \cite{zhao2025resmimic} or to guide whole-body control through HOI references \cite{wang2023physhoi,wang2025skillmimic,xu2025intermimic}, enabling humanoid robots to acquire diverse HOI skills.

\begin{figure}[t]
    \centering
    \includegraphics[width=0.95\columnwidth]{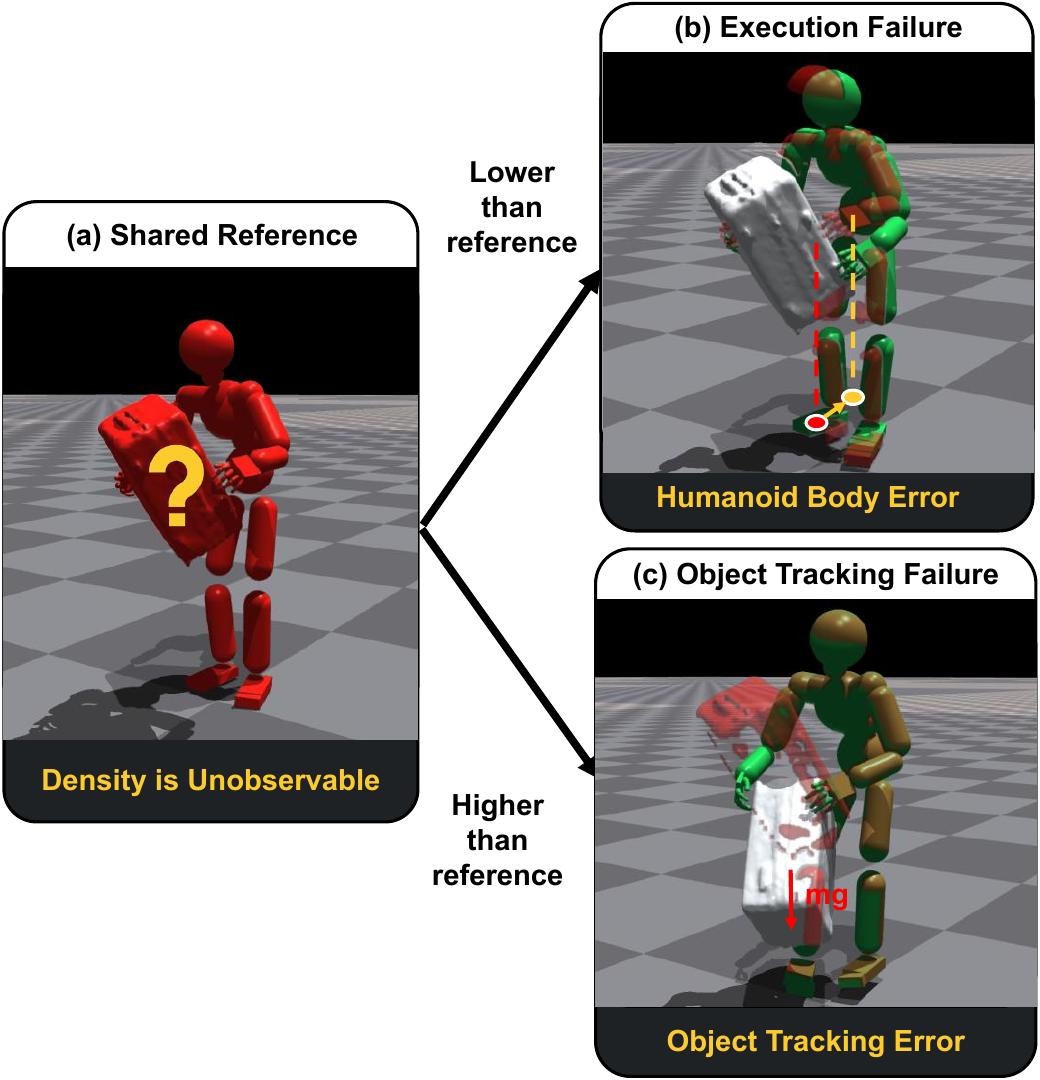}
    \caption{
    \textbf{Motivation of density-aware policy adaptation.}
    Density variation can lead to both execution failure and reference-induced failure under the same HOI reference.
    }
    \label{fig:motivation}
    \Description{Density variation can lead to both execution failure and reference-induced failure under the same HOI reference.}
\end{figure}

However, HOI references typically describe human--object motion without fully specifying the physical conditions that influence the interaction. 
Changes in object density, for example, can alter the resulting dynamics and make the demonstrated motion less compatible with the changed physical conditions.
As illustrated in Fig.~\ref{fig:motivation}, unobserved variation in object density can lead to two distinct failures under the same HOI reference.  
At lower density, the altered interaction dynamics may disrupt whole-body coordination, resulting in execution failure. 
At higher density, the increased object mass may prevent the controller from maintaining the referenced object motion, leading to object tracking failure.
These failures indicate that density variation requires not only adapting policy execution to the changed interaction dynamics, but also adapting reliance on the HOI reference.

To address these issues, we propose DAPR, a density-aware policy adaptation framework for reference-guided whole-body loco-manipulation. 
First, we propose to pre-train a density estimator to infer object density online from recent interaction history, and condition a reference-guided base policy on the inferred density to adapt policy execution to various interaction dynamics. 
However, adapting policy execution alone is insufficient when the suitability of the HOI reference also varies across densities. 
To address this variation in reference suitability, we consider the body-region structure of human whole-body motion, where task-dependent coordination spans multiple regions \cite{kimura2021coordination,kaminski2007wholebodyreaching} and external load can affect them non-uniformly \cite{schipplein1990lifting}. 
Accordingly, DAPR models reference reliance at the region level and learns it through counterfactual rollouts that evaluate how different reference constraints affect task feasibility and interaction quality.
The predicted reliance then guides a residual policy to selectively adjust whole-body behavior where the HOI reference becomes less suitable. 
Together, these two components allow DAPR to adapt both policy execution and reference reliance under varying object density.

We evaluate DAPR across diverse HOI tasks and object densities against recent humanoid control baselines, domain randomization, and an oracle density-conditioned policy. 
DAPR achieves higher success rates across the evaluated tasks and generalizes effectively to unseen object densities. 
We conduct ablations on the two adaptation components, as well as the residual policy and density inference designs. 
The results show complementary gains from adapting policy execution and reference reliance, while validating the residual policy and density inference designs. 
Additional attribution stability analyses show that the learned reference reliance remains consistent across most tasks and refinement rounds. 
Overall, these results demonstrate the benefit of jointly adapting policy execution and body-region-wise reference reliance under varying object density.
\section{Related Work}

\subsection{Reference-Guided Loco-Manipulation}

Human motion data provide an important source of supervision for physics-based character control\cite{luo2024pulse, he2024h2o, he2024omnih2o}. 
DeepMimic learns physically executable character motions from reference trajectories \cite{peng2018deepmimic}. 
AMP reduces reliance on frame-wise imitation rewards by learning an adversarial motion prior \cite{peng2021amp}, while ASE further learns reusable skill representations from motion data \cite{peng2022ase}. 
Subsequent work extends motion-driven control to humanoid whole-body settings. 
PHC scales physics-based humanoid control to large motion datasets \cite{luo2023phc}, MaskedMimic supports whole-body motion generation from partial motion conditioning \cite{tessler2024maskedmimic}, and HOVER further develops flexible motion-conditioned whole-body humanoid control \cite{he2025hover}.

Building on this progress, recent work extends motion-driven humanoid control to human--object interaction \cite{cao2026weave, luo2024omnigrasp}. 
PhysHOI introduces physics-based whole-body HOI imitation from kinematic demonstrations and explicitly models human--object contacts through a contact graph \cite{wang2023physhoi}. 
SkillMimic further studies how a unified policy can acquire and reuse multiple interaction skills from HOI demonstrations \cite{wang2025skillmimic}. 
InterMimic scales this paradigm to diverse full-body interactions with heterogeneous objects and imperfect MoCap data \cite{xu2025intermimic}. 
UniHSI takes a different route by organizing interaction through Chains of Contacts that encode contact relations between the humanoid and manipulated objects \cite{xiao2024unihsi}. 
These methods extend whole-body humanoid control from human motion to physically coupled human--object interaction.

Recent methods further relax the dependence on direct frame-wise HOI imitation. 
ResMimic combines a human-motion controller with residual control to account for object interaction \cite{zhao2025resmimic}. 
WoCoCo instead structures whole-body manipulation around contact stages, using contact relations to organize task execution \cite{zhang2025wococo}. 
These approaches broaden how HOI information can guide whole-body control beyond direct frame-wise imitation.

Despite these advances, existing methods generally treat the provided HOI reference or interaction constraints as fixed task specifications. 
When object physical properties change, both the resulting interaction dynamics and the suitability of the given HOI reference may change. 
Existing reference-guided HOI control rarely models such changes in reference reliance explicitly.

\subsection{Adaptation to Latent Interaction Dynamics}

Prior work in robot control adapts policies to latent physical conditions using recent interaction history. 
UP-OSI performs online system identification to estimate unknown dynamics parameters and conditions the policy on these estimates \cite{yu2017uposi}. 
RMA uses recent state-action history to infer latent environment factors, enabling rapid adaptation to changing physical conditions \cite{kumar2021rma}. 
Together, these methods illustrate a common paradigm: using interaction history to infer latent physical conditions and adapt policy execution accordingly.

The same adaptation paradigm extends to manipulation with varying object properties. 
In-Hand RMA uses proprioceptive history to adapt manipulation to unseen object variations \cite{qi2023inhandrma}, while RMA$^2$ studies latent-dynamics adaptation on a fixed-base manipulator, considering object-related factors such as shape, density, and friction \cite{liang2024rma2}. 
Related work in whole-body control and loco-manipulation focuses more on adapting execution to external loads and interaction forces \cite{murooka2021locomanip, he2025asap}. 
Foster et al. estimate inertial parameters online to compensate for model bias induced by external loads \cite{foster2024inertial}, while FALCON learns force-adaptive humanoid loco-manipulation under varying end-effector forces \cite{zhang2026falcon}.

While latent object properties have been considered in fixed-base manipulation, adaptation in whole-body and loco-manipulation primarily targets externally applied loads and interaction forces. 
In reference-guided HOI, however, a different source of uncertainty remains underexplored. 
HOI references do not directly specify the physical properties of the manipulated object that affect the underlying interaction dynamics. 
This setting therefore motivates adapting not only policy execution to latent dynamics, but also reference reliance under changing physical conditions.

\section{Method}

\begin{figure*}[t]
    \centering
    \includegraphics[width=0.90\textwidth]{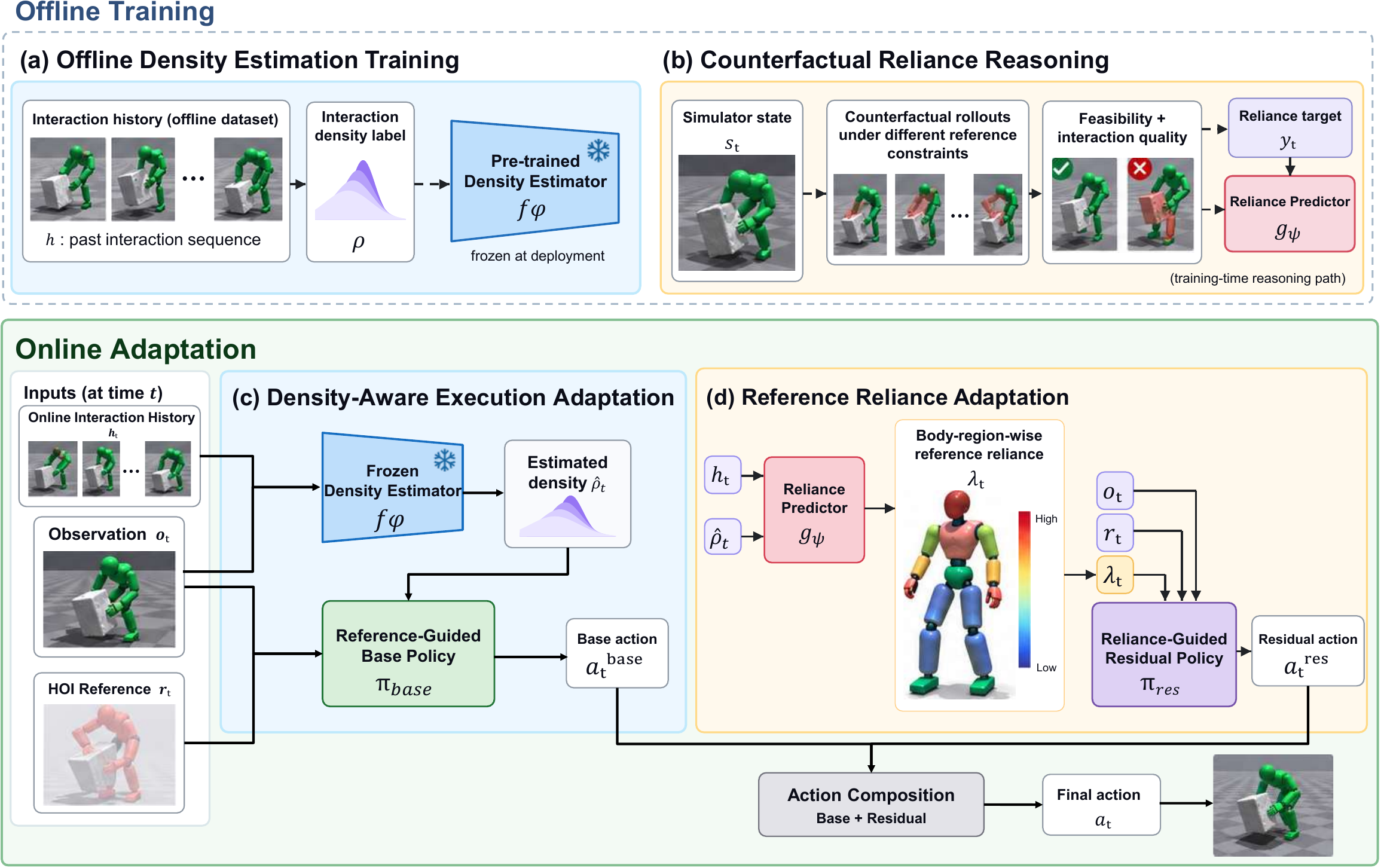}
    \caption{Overview of DAPR. Offline supervision learns density estimation and reference-reliance prediction, which support Density-Aware Execution Adaptation and Reference Reliance Adaptation during deployment.}
    \label{fig:overview}
\end{figure*}

\begin{sloppypar}
We formulate DAPR for reference-guided whole-body loco-manipulation under varying object density. As shown in Fig.~\ref{fig:overview}, the framework addresses density variation through two complementary adaptation mechanisms. 
Density-Aware Execution Adaptation accounts for changes in interaction dynamics, while Reference Reliance Adaptation adjusts body-region-wise reliance on the HOI reference.
\end{sloppypar}

\subsection{Problem Formulation}

We consider reference-guided whole-body loco-manipulation with latent object density. 
Let \(s_t\) denote the environment state at time step \(t\), \(o_t\) the observation available to the controller, and \(a_t\) the executed whole-body action. 
The manipulated object has a true density \(\rho\), which remains fixed within an episode but is not directly available to the controller. 
Since object density affects the interaction dynamics between the humanoid and the object, we model the state transition as
\[
s_{t+1}\sim P_{\rho}(\cdot \mid s_t,a_t),
\qquad
o_t\sim\mathcal{O}(\cdot \mid s_t),
\]
where \(P_{\rho}\) denotes the transition distribution parameterized by object density \(\rho\), and \(\mathcal{O}\) denotes the observation process. 
Thus, even under the same HOI reference, different values of \(\rho\) may induce different interaction responses.

At each time step, the controller additionally receives an HOI reference \(r_t\) describing the desired human and object motion. 
Because the current observation alone may not fully reveal the latent interaction dynamics, we define the recent interaction history as
\[
h_t
=
\left(
o_{t-H+1:t},
r_{t-H+1:t},
a_{t-H:t-1}
\right),
\]
where \(H\) denotes the history horizon, \(o_{t-H+1:t}\) and \(r_{t-H+1:t}\) denote the observation and HOI-reference sequences up to the current time step, respectively, and \(a_{t-H:t-1}\) denotes the sequence of previously executed actions. 
The interaction history \(h_t\) therefore summarizes the information accumulated from recent humanoid--object interactions.

Under varying physical conditions, the suitability of the same HOI reference may differ across body regions. 
We therefore partition the humanoid body into \(K\) regions and define the body-region-wise reference reliance at time step \(t\) as
\[
\boldsymbol{\lambda}_t
=
[\lambda_{t,1},\ldots,\lambda_{t,K}]
\in [0,1]^K,
\]
where \(K\) denotes the number of body regions and \(\lambda_{t,k}\) denotes the reliance of the \(k\)-th body region on the HOI reference. A larger \(\lambda_{t,k}\) indicates stronger adherence to the reference, while a smaller value allows greater deviation under the current interaction conditions.

We formulate the control problem as jointly determining the whole-body action \(a_t\) and body-region-wise reference reliance \(\boldsymbol{\lambda}_t\) from the current observation \(o_t\), HOI reference \(r_t\), and recent interaction history \(h_t\). 
Let \(\Pi\) denote this joint decision process:
\[
(a_t,\boldsymbol{\lambda}_t)
\sim
\Pi(\cdot \mid o_t,r_t,h_t).
\]
The objective is to maximize long-horizon task performance under varying object densities:
\[
\Pi^{\star}
=
\arg\max_{\Pi}
\;
\mathbb{E}
\left[
\sum_{t=0}^{T-1}
\gamma^t
R(s_t,a_t,r_t;\boldsymbol{\lambda}_t)
\right],
\]
where \(T\) denotes the episode horizon, \(\gamma\in(0,1]\) is the discount factor, and \(R(s_t,a_t,r_t;\boldsymbol{\lambda}_t)\) denotes the task reward under state \(s_t\), executed action \(a_t\), HOI reference \(r_t\), and body-region-wise reference reliance \(\boldsymbol{\lambda}_t\). 
The expectation is taken over object densities, environment transitions induced by \(P_{\rho}\), and trajectories generated by \(\Pi\).

This formulation requires the controller to address two coupled adaptation problems: changes in interaction dynamics induced by latent object density, and changes in body-region-wise reliance on the HOI reference under different physical conditions.

\subsection{Density-Aware Execution Adaptation}

As illustrated in Fig.~\ref{fig:overview}(c), DAPR first adapts policy execution to density-dependent interaction dynamics by inferring object density online. 
Given the recent interaction history \(h_t\) defined in Sec.~3.1, we estimate the current object density as
\[
\hat{\rho}_t = f_\phi(h_t),
\]
where \(f_\phi\) denotes the density estimator with parameters \(\phi\), and \(\hat{\rho}_t\) is the estimated density at time step \(t\). 
The estimated density serves as an explicit dynamics-related context for the subsequent reference-guided control policy.

The density estimator is trained offline, as shown in Fig.~\ref{fig:overview}(a). 
We collect interaction histories under different object densities and use the corresponding ground-truth density values as supervision. 
Specifically, \(f_\phi\) consists of a GRU encoder followed by an MLP regression head. 
The GRU encodes the recent interaction sequence, while the MLP maps the resulting temporal representation to a normalized density estimate. 
The estimator is trained with mean squared error (MSE) and is frozen during subsequent policy learning and deployment. 
During execution, its prediction is updated from the evolving interaction history without additional parameter optimization.

We adopt the InterMimic teacher architecture \cite{xu2025intermimic} as the reference-guided base policy backbone and augment it with density conditioning. 
The actor and critic retain the original MLP backbone, while the inferred density is injected through feature-wise linear modulation (FiLM). 
Given the current observation \(o_t\), HOI reference \(r_t\), and estimated density \(\hat{\rho}_t\), the base policy produces
\[
a_t^{\mathrm{base}}
=
\pi_{\mathrm{base}}
(o_t,r_t,\hat{\rho}_t),
\]
where \(a_t^{\mathrm{base}}\) denotes the density-conditioned base action. For an intermediate feature \(z\), the FiLM operation is written as
\[
\operatorname{FiLM}(z;\hat{\rho}_t)
=
\gamma(\hat{\rho}_t)\odot z
+
\beta(\hat{\rho}_t),
\]
where \(\gamma(\hat{\rho}_t)\) and \(\beta(\hat{\rho}_t)\) denote density-conditioned feature-wise scaling and shifting parameters, respectively, and \(\odot\) denotes element-wise multiplication. 
This conditioning allows the base policy to adapt its execution according to the inferred object density and the resulting interaction dynamics.

\subsection{Reference Reliance Adaptation}

Even with density-conditioned execution, the suitability of a given HOI reference can vary across body regions under changing physical conditions. 
As illustrated in Fig.~\ref{fig:overview}(b,d), DAPR models body-region-wise reference reliance through counterfactual supervision and uses the predicted reliance to guide residual whole-body adaptation.
We introduce regional reference constraints, derive state-dependent reliance supervision through counterfactual reasoning, and use the predicted reliance to guide residual control.

\subsubsection{Body-Region-Wise Reference Reliance}

We partition the humanoid body into \(K=7\) regions: the left and right hands, left and right arms, torso, and left and right leg-and-foot regions. This provides a regional granularity for modulating the reference reliance defined in Sec.~3.1 without assuming a fixed biomechanical decomposition.

To expose the policy to different regional reference constraints, we introduce a constraint mask
\[
\mathbf m_t=[m_{t,1},\ldots,m_{t,K}],
\qquad
m_{t,k}\in\{\eta,1\},\;\;0<\eta<1,
\]
where \(m_{t,k}=1\) retains a strict reference constraint and \(m_{t,k}=\eta\) relaxes the corresponding regional position and rotation tracking terms. Let
\[
\mathcal R(\mathbf m)
=
\{k:m_k=\eta\},
\qquad
|\mathcal R(\mathbf m)|\leq M=3,
\]
denote the relaxed regions. During training, we randomly sample such partially relaxed configurations to expose the policy to different reference-reliance patterns.

We hold \(\mathbf m_t\) fixed within each option and provide the normalized option phase \(\tau_t\in[0,1]\) together with the mask to the policy. This randomized conditioning can be represented by the augmented state
\[
\tilde{s}_t=(s_t,\mathbf m_t,\tau_t),
\]
where \(s_t\) includes the state information required to determine the environment dynamics and HOI reference progression.

\paragraph{Proposition 1.}
For a fixed episode-level object density \(\rho\), if \(\mathbf m_t\) follows a fixed option-transition rule, then \(\tilde{s}_t=(s_t,\mathbf m_t,\tau_t)\) defines a stationary augmented MDP under randomized regional reference conditioning.

\paragraph{Proof sketch.}
The environment transition depends only on \((s_t,a_t)\), while the mask and option phase follow a fixed Markov update rule from \((\mathbf m_t,\tau_t)\). Their joint transition is therefore time-homogeneous, and the regionally modulated reward can likewise be expressed as a time-invariant function of the augmented state and action. A complete proof is provided in Sec.~A.1 of the supplementary material.

\subsubsection{Counterfactual Reliance Reasoning}

Randomized conditioning alone does not determine which regions should remain strict under the current interaction condition. 
We therefore evaluate alternative regional constraints through counterfactual rollouts. 
The candidate set is
\[
\mathcal M
=
\left\{
\mathbf m\in\{\eta,1\}^{K}
:
|\mathcal R(\mathbf m)|\leq M
\right\}.
\]
With \(K=7\) and \(M=3\), this yields 64 candidate configurations. 
From the same simulator state \(s_t\) and HOI reference progression, we perform an \(H_{\mathrm{cf}}\)-step rollout with the current policy for each \(\mathbf m\in\mathcal M\), where \(H_{\mathrm{cf}}\) denotes the counterfactual rollout horizon.

We define the reference feasibility indicator
\[
\mathcal F(s_t,\mathbf m)\in\{0,1\},
\]
where \(\mathcal F(s_t,\mathbf m)=1\) if all regions remaining strict under \(\mathbf m\) satisfy the prescribed position and rotation tracking criteria; relaxed regions are excluded from this feasibility test. We separately evaluate rollout quality by \(J_{H_{\mathrm{cf}}}(s_t,\mathbf m)\), which accounts for object-related task progress, contact geometry, whole-body stability, and early termination. Human-body HOI-reference tracking is handled separately through \(\mathcal F\). The detailed definition of \(J_{H_{\mathrm{cf}}}\) is provided in Sec.~B.5 of the supplementary material.

Among feasible candidates, we define
\[
\begin{aligned}
J_{H_{\mathrm{cf}}}^{\star}(s_t)
&=
\max_{\mathbf m\in\mathcal M:\mathcal F(s_t,\mathbf m)=1}
J_{H_{\mathrm{cf}}}(s_t,\mathbf m),\\
\mathcal M_{\epsilon}(s_t)
&=
\left\{
\mathbf m\in\mathcal M:
\mathcal F(s_t,\mathbf m)=1,\;
J_{H_{\mathrm{cf}}}(s_t,\mathbf m)
\geq
J_{H_{\mathrm{cf}}}^{\star}(s_t)-\epsilon
\right\},
\end{aligned}
\]
where \(\epsilon\geq0\) is the near-optimal quality margin.

We construct the body-region-wise reliance target \(\mathbf y_t=[y_{t,1},\ldots,y_{t,K}]\), with
\[
y_{t,k}
=
\frac{
\displaystyle
\sum_{\mathbf m\in\mathcal M_{\epsilon}(s_t)}
w(\mathbf m)\,
\mathbb I[m_k=1]
}{
\displaystyle
\sum_{\mathbf m\in\mathcal M_{\epsilon}(s_t)}
w(\mathbf m)
},
\]
where \(w(\mathbf m)\geq0\) is a quality-dependent weight and \(\mathbb I[\cdot]\) is the indicator function. Thus, a region receives higher target reliance when it remains strict across high-quality feasible counterfactual configurations.

We train a GRU--MLP reliance predictor \(g_\psi\), parameterized by \(\psi\), to regress the counterfactual target \(\mathbf y_t\):
\[
\boldsymbol{\lambda}_t
=
g_\psi(h_t,\hat{\rho}_t)
\]
Because the attribution depends on the execution capability of the current policy, we iteratively regenerate counterfactual supervision and refine the predictor as the policy is updated.

Let \(\mathcal T_{\mathrm{feas}}(s_t,\mathbf m)\) denote the trajectories satisfying all strict regional constraints under \(\mathbf m\).

\paragraph{Proposition 2.}
If
\[
\mathcal R(\mathbf m)
\subseteq
\mathcal R(\mathbf m'),
\]
then
\[
\mathcal T_{\mathrm{feas}}(s_t,\mathbf m)
\subseteq
\mathcal T_{\mathrm{feas}}(s_t,\mathbf m').
\]
Thus, relaxing additional regional reference constraints cannot reduce reference feasibility, although it does not imply improved interaction quality or task success. This follows because relaxing additional regional constraints removes feasibility requirements without introducing new ones. A complete proof is provided in Sec.~A.2 of the supplementary material.

\subsubsection{Reliance-Guided Residual Adaptation}

During deployment, counterfactual rollouts are no longer required, and the trained reliance predictor remains fixed. It predicts \(\boldsymbol{\lambda}_t\) from the current interaction history and density estimate, which is mapped to the regional constraint mask used for the current option:
\[
\mathbf m_t
=
\mathcal G(\boldsymbol{\lambda}_t),
\]
where \(\mathcal G(\cdot)\) preferentially relaxes regions with lower predicted reliance while enforcing the same upper bound \(M\). Detailed selection and update rules are provided in Sec.~B.7 of the supplementary material.

Given the current observation \(o_t\), HOI reference \(r_t\), density estimate \(\hat{\rho}_t\), regional constraint mask \(\mathbf m_t\), and option phase \(\tau_t\), the residual policy produces
\[
a_t^{\mathrm{res}}
=
\pi_{\mathrm{res}}
(o_t,r_t,\hat{\rho}_t,\mathbf m_t,\tau_t).
\]
The residual policy is optimized on top of the fixed density-conditioned base policy, using the regional constraint mask to guide corrective behavior where the HOI reference is less suitable.

The final action is
\[
a_t
=
\operatorname{clip}
\left(
a_t^{\mathrm{base}}
+
\alpha\tanh(a_t^{\mathrm{res}}),
-1,1
\right),
\]
where \(\alpha>0\) controls the residual magnitude. Thus, the base policy adapts execution to inferred object dynamics, while the residual policy selectively adjusts whole-body behavior according to body-region-wise reference reliance.

\section{Experiments}

We evaluate DAPR across seven whole-body HOI tasks under varying object densities, including both seen and unseen density conditions. The evaluation compares DAPR with existing humanoid control methods as well as density-aware alternatives based on domain randomization and oracle density information. To evaluate DAPR comprehensively under density variation, we consider three questions. \textbf{Q1:} Does DAPR improve whole-body loco-manipulation under varying object densities compared with existing methods? \textbf{Q2:} Does DAPR generalize to unseen object densities beyond the density conditions used for training? \textbf{Q3:} How does body-region-wise reference reliance vary across object densities and interaction stages? We further conduct ablation studies to examine the contributions of the two adaptation mechanisms and key design choices.

\subsection{Experimental Setup}

\paragraph{Tasks and Evaluation Setting.}
We conduct experiments in the Isaac Gym environment used by InterMimic \cite{xu2025intermimic}, using human--object interaction demonstrations from OMOMO \cite{li2023omomo} as HOI references. 
The evaluation covers seven object-interaction tasks involving diverse whole-body behaviors, including lifting, carrying, dragging, and placing objects. 
For each task and reference, we keep the HOI reference and object geometry fixed and vary only the object density. 
This changes the object mass and resulting humanoid--object interaction dynamics while preserving the demonstrated motion and object geometry.

\paragraph{Density Conditions.}
Training uses densities \(\{200,400,600,800\}\), which induce substantially different interaction dynamics.
We evaluate the policies under both seen and unseen densities.
Unseen interpolation densities lie within the training range but are excluded from training, while unseen extrapolation conditions use densities outside the training range and span from 50 to 1000.
Object density remains fixed within each episode. The exact full density grid is provided in Sec.~C.2 of the supplementary material.

\begin{table*}[!t]
    \centering
    \caption{
    Success rate (SR, \%) across seven whole-body HOI tasks under seen and unseen object densities.
    Each entry reports \textbf{Seen / Unseen} SR.
    Seen results are averaged over density conditions used during training, while unseen results aggregate interpolation and extrapolation conditions.
    }
    \label{tab:main_results}
    \resizebox{\textwidth}{!}{
    \begin{tabular}{lcccccccc}
        \toprule
        Method
        & Suitcase
        & LargeBox
        & Trashcan
        & SmallBox
        & PlasticBox
        & LargeTable
        & WhiteChair
        & Avg. \\
        \midrule

        InterMimic Teacher
        & 51.35 / 47.62
        & 60.21 / 60.30
        & 10.47 / 10.26
        & 47.76 / 45.61
        & 35.78 / 35.69
        & 26.46 / 24.99
        & 37.24 / 34.81
        & 38.47 / 37.04 \\

        ResMimic
        & 48.18 / 46.04
        & 40.16 / 38.24
        & 7.71 / 7.99
        & 36.82 / 34.64
        & 57.19 / 55.72
        & 24.69 / 24.19
        & 31.09 / 31.52
        & 35.12 / 34.05 \\

        MaskedMimic
        & 54.11 / 52.54
        & 77.86 / 75.02
        & 7.24 / 7.54
        & 54.27 / 53.36
        & 22.66 / 21.78
        & 30.73 / 31.22
        & 29.11 / 28.20
        & 39.43 / 38.52 \\

        Domain Randomization
        & 65.31 / 63.23
        & 84.74 / 80.76
        & 8.91 / 8.61
        & 65.94 / 65.77
        & 48.96 / 45.52
        & 35.21 / 34.84
        & 41.82 / 40.39
        & 50.13 / 48.44 \\

        Oracle Density-Conditioned
        & 75.62 / \textbf{74.76}
        & 73.33 / 72.26
        & 27.60 / 27.01
        & 73.80 / 73.84
        & 71.88 / 70.30
        & 32.08 / 31.60
        & 43.75 / 41.79
        & 56.87 / 55.94 \\

        \textbf{DAPR}
        & \textbf{76.88} / 74.27
        & \textbf{84.84 / 81.48}
        & \textbf{34.22 / 33.38}
        & \textbf{85.99 / 86.18}
        & \textbf{77.97 / 73.33}
        & \textbf{37.86 / 37.24}
        & \textbf{56.51 / 53.77}
        & \textbf{64.90 / 62.81} \\

        \bottomrule
    \end{tabular}
    }
\end{table*}

\paragraph{Baselines.}
We compare DAPR with the following methods.

\textbf{InterMimic Teacher.}
We use the original reference-guided teacher policy from InterMimic \cite{xu2025intermimic}, trained under the default object-density setting used by InterMimic.

\textbf{ResMimic.}
We reimplement the residual-control mechanism of ResMimic under our unified structured-HOI setting, providing the residual policy with the same structured interaction observation used by the other compared methods.

\textbf{MaskedMimic.}
We reimplement the masked motion-conditioning mechanism of MaskedMimic using the same policy backbone and structured-HOI setting as the other compared methods for controlled comparison.

\textbf{Domain Randomization.}
We train a conventional domain-randomization baseline by randomizing object density during training without explicitly estimating density.

\textbf{Oracle Density-Conditioned Policy.}
We use the same density-conditioned base-policy design as DAPR, but provide the ground-truth object density during both training and execution. This removes density-estimation uncertainty while excluding body-region-wise reference-reliance adaptation.

All compared methods are implemented under the same simulation setting with comparable policy-training budgets. Except for the InterMimic Teacher, which follows its default density setting, all methods are trained over the same object-density range as DAPR.

\paragraph{Evaluation Metric.}
We use Success Rate (SR, \%) as the primary evaluation metric. For each task, we evaluate 30 fixed HOI references with 16 randomized rollouts per reference and density condition, yielding 480 episodes per method/task/density condition. We report the percentage of successful episodes, where an episode is considered successful if the policy completes the full reference horizon without triggering a failure or reset condition. We additionally report Reference Coverage (RC, \%), which measures the proportion of reference--density conditions for which at least one evaluation rollout succeeds.

\subsection{Performance across Density Conditions}

\paragraph{Overall Performance.}
To answer \textbf{Q1}, we evaluate whether DAPR improves whole-body loco-manipulation performance under varying object densities compared with existing methods.
Table~\ref{tab:main_results} reports the success rate across the seven whole-body HOI tasks under both seen and unseen object densities.
Each entry reports the aggregated SR over the corresponding density conditions for a given task.
Detailed Reference Coverage (RC) results across tasks and density conditions are provided in Sec.~D.1 of the supplementary material.
DAPR achieves the highest macro-average SR under both seen and unseen densities, reaching 64.90\% and 62.81\%, respectively, and obtains the best performance on most task-density aggregates.
Compared with the InterMimic Teacher, the results highlight the importance of adapting the controller when object density departs from the default setting.
Compared with domain randomization, DAPR maintains substantially higher performance while adapting execution using inferred density and body-region-wise reference reliance.

The oracle density-conditioned policy provides an additional comparison by removing density-estimation uncertainty while retaining density-conditioned execution.
Despite not observing the ground-truth density, DAPR achieves higher macro-average SR than the oracle policy under both seen and unseen densities.
This result suggests that accurate density information alone may be insufficient when changes in physical conditions also alter the suitability of the original HOI reference.

\begin{table}[!ht]
    \centering
    \caption{
        Performance and reference coverage across density regimes.
        Each entry reports SR / RC (\%), macro-averaged across the seven tasks.
        InterMimic, DR, and Oracle denote InterMimic Teacher, Domain Randomization, and Oracle Density-Conditioned Policy, respectively.
    }
    \label{tab:density_generalization}
    \small
    \setlength{\tabcolsep}{3.5pt}

    \resizebox{\columnwidth}{!}{%
        \begin{tabular}{lcccc}
            \toprule
            Method
            & Default
            & Seen Shift
            & Unseen Interp.
            & Unseen Extrap. \\
            \midrule

            InterMimic
            & 45.51 / 59.52
            & 36.12 / 53.65
            & 39.38 / 54.66
            & 34.03 / 51.02 \\

            ResMimic
            & 36.13 / 51.43
            & 34.78 / 49.52
            & 35.72 / 49.42
            & 31.90 / 46.19 \\

            MaskedMimic
            & 40.51 / 55.71
            & 39.07 / 53.81
            & 39.88 / 54.13
            & 36.78 / 53.27 \\

            DR
            & 50.06 / 61.43
            & 50.15 / 61.11
            & 50.17 / 61.48
            & 46.23 / 60.61 \\

            Oracle
            & 57.08 / 68.57
            & 56.80 / 68.10
            & 57.03 / 68.62
            & 54.52 / 67.62 \\

            \textbf{DAPR}
            & \textbf{63.39 / 71.90}
            & \textbf{65.40 / 71.11}
            & \textbf{65.33 / 71.06}
            & \textbf{59.57 / 70.20} \\

            \bottomrule
        \end{tabular}%
    }
\end{table}

\begin{figure*}[!b]
    \centering
    \includegraphics[width=\textwidth]{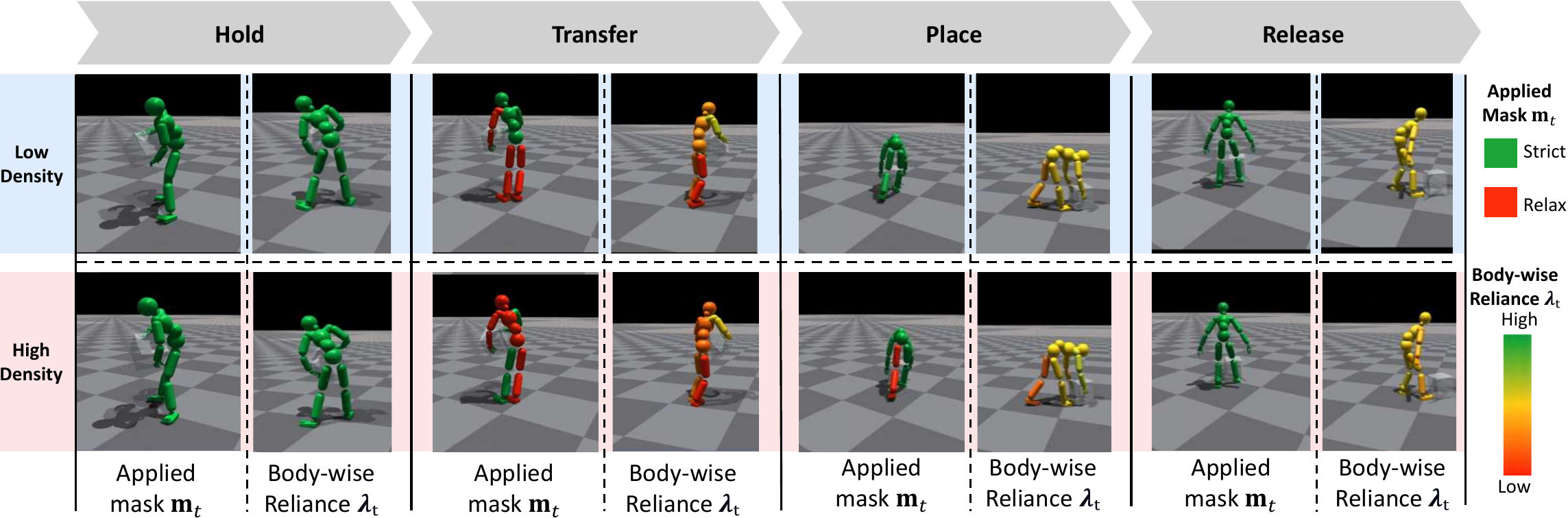}
    \caption{
    Visualization of body-region-wise reference reliance under different object densities.
    Two successful rollouts use the same HOI reference but different object densities.
    Stage-aligned snapshots illustrate how the predicted regional reference reliance and selected regional constraints evolve over the interaction.
    }
    \label{fig:reliance_visualization}
\end{figure*}

\paragraph{Generalization to Unseen Densities.}
To answer \textbf{Q2}, we evaluate generalization across the default, seen-shift, unseen-interpolation, and unseen-extrapolation density regimes.
Table~\ref{tab:density_generalization} reports both SR and Reference Coverage (RC), macro-averaged across the seven tasks.
DAPR achieves nearly identical SR under seen-shift and unseen-interpolation densities, with 65.40\% and 65.33\%, respectively, indicating stable generalization to unseen densities within the training range.
Under unseen extrapolation, its SR decreases to 59.57\% but remains the highest among all compared methods.

The RC results show that methods trained across the density range generally maintain relatively stable reference coverage from seen to unseen conditions, but at different overall performance levels.
Domain randomization remains stable at a lower SR/RC level, while the oracle density-conditioned policy maintains a higher level of performance.
DAPR further achieves the highest SR and RC across all four regimes, demonstrating cross-density robustness at the highest overall performance and reference-coverage level among the compared methods.

\begin{table*}[t]
    \centering
    \caption{
    Ablation of the two adaptation mechanisms.
    We report success rate (SR, \%) across all seven tasks.
    }
    \label{tab:abl_a}
    \resizebox{\textwidth}{!}{
    \begin{tabular}{lcccccccc}
        \toprule
        Variant
        & Suitcase
        & LargeBox
        & Trashcan
        & PlasticBox
        & SmallBox
        & WhiteChair
        & LargeTable
        & Avg. \\
        \midrule

        w/o Reference Reliance Adaptation
        & 65.23
        & 83.33
        & 21.77
        & 60.21
        & 83.75
        & 50.62
        & 36.04
        & 56.99 \\

        w/o Density-Aware Execution Adaptation
        & 71.94
        & 80.24
        & 24.49
        & 65.54
        & 73.04
        & 50.51
        & 32.26
        & 56.86 \\

        w/o Both
        & 64.48
        & 81.67
        & 10.00
        & 33.23
        & 68.65
        & 45.00
        & 27.83
        & 47.27 \\

        \textbf{DAPR}
        & \textbf{81.46}
        & \textbf{88.12}
        & \textbf{30.42}
        & \textbf{69.38}
        & \textbf{85.62}
        & \textbf{63.54}
        & \textbf{37.08}
        & \textbf{65.09} \\

        \bottomrule
    \end{tabular}
    }
\end{table*}

\paragraph{Reference-Reliance Visualization.}
To answer \textbf{Q3}, we qualitatively examine how body-region-wise reference reliance varies across object densities and interaction stages. 
Figure~\ref{fig:reliance_visualization} shows how body-region-wise reference reliance changes during execution. We compare two successful rollouts using the same HOI reference but different object densities and visualize stage-aligned snapshots across Hold, Transfer, Place, and Release. The applied mask shows the selected strict and relaxed regional constraints, while the body-wise coloring visualizes the continuous predicted reference reliance. The two density conditions exhibit similar reliance patterns during Hold and Release, whereas larger differences emerge during Transfer and Place. Under the higher-density condition, DAPR more frequently relaxes torso and leg regions during these load-bearing stages. This region-specific pattern is qualitatively consistent with prior findings that external load can affect whole-body coordination non-uniformly across body regions \cite{schipplein1990lifting}.

\subsection{Ablation Studies}

To assess the contributions of DAPR's main components, we ablate the two core adaptation mechanisms and the key design choices in Secs.~3.2 and 3.3.
All ablation results are averaged over the seen and unseen-interpolation density conditions.

\paragraph{Core Adaptation Mechanisms.}
Table~\ref{tab:abl_a} evaluates Density-Aware Execution Adaptation and Reference Reliance Adaptation across all seven tasks. Full DAPR achieves the highest SR on every task. Removing Reference Reliance Adaptation reduces the average SR from 65.09\% to 56.99\%, while removing Density-Aware Execution Adaptation lowers it to 56.86\%. Removing both further decreases the average SR to 47.27\%. These results show that the two adaptation mechanisms both contribute to performance and provide complementary gains.

\paragraph{Density Inference and Conditioning Design.}
We next examine the density-estimation and base-policy conditioning designs in Sec.~3.2. As shown in Table~\ref{tab:abl_b}, we conduct this ablation on Suitcase and LargeBox, the two tasks with the largest relative mass variation among the seven evaluated tasks, where density variation induces more pronounced changes in interaction dynamics. For density inference, the GRU-based density estimator achieves lower MSE than the MLP-based estimator on both tasks, showing the benefit of temporal modeling of recent interaction history for density estimation. For density conditioning, FiLM yields higher SR than direct concatenation for a fixed density estimator, while the GRU-based estimator also outperforms the MLP-based estimator for a fixed conditioning mechanism. The GRU-based density estimator with FiLM conditioning achieves the highest SR, reaching 63.23\% on Suitcase and 83.33\% on LargeBox. Together, the two comparisons favor temporal density inference and FiLM-based policy conditioning.

\begin{table}[!ht]
    \centering
    \caption{
    Ablation of density inference and base-policy conditioning on
    Suitcase and LargeBox, reported in terms of estimator MSE and control SR (\%).
    }
    \label{tab:abl_b}
    \resizebox{\columnwidth}{!}{
    \begin{tabular}{llcccc}
        \toprule
        \multirow{2}{*}{Estimator}
        & \multirow{2}{*}{Conditioning}
        & \multicolumn{2}{c}{Suitcase}
        & \multicolumn{2}{c}{LargeBox} \\
        \cmidrule(lr){3-4}
        \cmidrule(lr){5-6}
        &
        & MSE $\downarrow$
        & SR $\uparrow$
        & MSE $\downarrow$
        & SR $\uparrow$ \\
        \midrule

        \multirow{2}{*}{MLP}
        & Concat.
        & 0.10975
        & 55.73
        & 0.13107
        & 76.56 \\

        & FiLM
        & 0.10975
        & 60.46
        & 0.13107
        & 81.35 \\

        \midrule

        \multirow{2}{*}{GRU}
        & Concat.
        & \textbf{0.0623}
        & 57.40
        & \textbf{0.08925}
        & 80.24 \\

        & FiLM
        & \textbf{0.0623}
        & \textbf{63.23}
        & \textbf{0.08925}
        & \textbf{83.33} \\

        \bottomrule
    \end{tabular}
    }
\end{table}

\paragraph{Residual Conditioning Design.}
Finally, Table~\ref{tab:abl_c} examines the effect of conditioning the residual policy on density and body-region-wise reference reliance. We keep the remaining components unchanged and vary only the conditioning information provided to the residual policy. 
Full DAPR conditions on both the density estimate and learned reference reliance and achieves the highest average SR across the four evaluated tasks. Removing either input reduces the average performance, indicating that both conditioning signals contribute to residual-policy performance.

\begin{table}[!ht]
    \centering
    \caption{
        Ablation of density and reference-reliance conditioning in the
        residual policy, reported as SR (\%).
    }
    \label{tab:abl_c}
    \small
    \setlength{\tabcolsep}{3.0pt}

    \resizebox{\columnwidth}{!}{%
        \begin{tabular}{lccccc}
            \toprule
            Variant
            & Suitcase
            & LargeBox
            & SmallBox
            & Trashcan
            & Avg. \\
            \midrule

            w/o Reliance Input
            & 68.33
            & 83.33
            & 76.83
            & \textbf{33.71}
            & 65.55 \\

            w/o Density Input
            & 73.75
            & 85.45
            & 81.96
            & 30.26
            & 67.86 \\

            Random Reliance
            & 74.17
            & 82.36
            & 74.27
            & 33.54
            & 66.09 \\

            Plain Residual
            & 68.54
            & 84.92
            & 72.08
            & 22.71
            & 62.06 \\

            \textbf{DAPR}
            & \textbf{81.46}
            & \textbf{88.12}
            & \textbf{85.62}
            & 30.42
            & \textbf{71.41} \\

            \bottomrule
        \end{tabular}%
    }
\end{table}

We further compare the learned reliance with a variant that uses randomly sampled regional constraint configurations instead of predictor-generated state-dependent reliance. 
This variant preserves regional constraint conditioning but removes the state-dependent attribution learned from counterfactual supervision. 
Its lower average performance than full DAPR shows that randomized regional conditioning alone does not account for the gain from learned reference reliance. 
Plain Residual removes both density and reliance conditioning and yields the lowest average SR, showing that the improvement cannot be explained by residual control alone.

\subsection{Diagnostic Analysis}

\paragraph{Density Inference across Tasks.}
We first examine how density-estimation accuracy varies across tasks with different density-induced interaction effects.
Table~\ref{tab:density_inference} reports the variation in object mass from the lowest to highest training density, normalized by the humanoid mass, together with the GRU estimator MSE.
Density estimation is generally more accurate on tasks with larger relative mass variation.
Suitcase and LargeBox exhibit the largest relative mass variation and the lowest MSE, while tasks with smaller relative mass variation generally yield higher estimation errors.
This trend suggests that larger density-induced changes in object mass relative to the humanoid provide more informative interaction cues for density inference.

\begin{table}[!ht]
\centering
\caption{Density inference across tasks. Relative mass variation is the
training-range mass change normalized by humanoid mass.}
\label{tab:density_inference}
\begin{tabular}{lcc}
\toprule
Task & Relative Mass Variation (pp) $\uparrow$ & Density MSE $\downarrow$ \\
\midrule
Suitcase   & 39.77 & 0.0623 \\
LargeBox   & 29.81 & 0.0892 \\
LargeTable & 18.64 & 0.1266 \\
SmallBox   & 10.67 & 0.1523 \\
WhiteChair &  6.32 & 0.1567 \\
PlasticBox &  4.36 & 0.1568 \\
Trashcan   &  2.08 & 0.1459 \\
\bottomrule
\end{tabular}
\end{table}

\paragraph{Reference-Reliance Stability.}
Table~\ref{tab:stability} reports Regional Label Flip across adjacent rounds,
Target Spearman for continuous reliance consistency, and Median Regret
relative to the best feasible counterfactual alternative.
Across the seven tasks, average Label Flip is 0.023, Target Spearman is
0.790, and Median Regret is 0.032, indicating limited attribution drift
while the selected regional configurations remain close to the best
feasible counterfactual alternatives.
Trashcan's lower Target Spearman is based on few common motions and
should therefore be interpreted cautiously.
Additional counterfactual diagnostics show that task-macro Certified
Coverage remains around 0.72 and the High-Confidence FP rate stays below
0.08 across all three refinement rounds; detailed round-wise statistics
are provided in Sec.~D.2 of the supplementary material.

\begin{table}[!ht]
    \centering
    \caption{
        Attribution stability across refinement rounds. Median Regret averages
        three rounds; Regional Label Flip and Target Spearman average two
        adjacent-round transitions.
    }
    \label{tab:stability}
    \small
    \setlength{\tabcolsep}{4.0pt}
    \renewcommand{\arraystretch}{0.92}
    \begin{tabular}{lccc}
            \toprule
            Task
            & Regret $\downarrow$
            & Label Flip $\downarrow$
            & Spearman $\uparrow$ \\
            \midrule

            Suitcase
            & 0.025
            & 0.015
            & 0.935 \\

            LargeBox
            & \textbf{0.014}
            & 0.012
            & \textbf{0.946} \\

            Trashcan
            & 0.065
            & 0.036
            & 0.274 \\

            PlasticBox
            & 0.036
            & 0.029
            & 0.839 \\

            SmallBox
            & 0.029
            & \textbf{0.000}
            & 0.887 \\

            WhiteChair
            & 0.026
            & 0.043
            & 0.914 \\

            LargeTable
            & 0.028
            & 0.024
            & 0.739 \\
            \midrule

            Avg.
            & 0.032
            & 0.023
            & 0.790 \\
            \bottomrule
    \end{tabular}
\end{table}

\section{Conclusion}

Reference-guided whole-body loco-manipulation under varying object density requires adapting both interaction dynamics and reliance on the HOI reference. DAPR addresses these coupled challenges through online density-aware execution adaptation and counterfactual body-region-wise reference-reliance reasoning for selective residual adaptation. Experiments across diverse HOI tasks and both seen and unseen density conditions show improved task performance, with complementary contributions from the two adaptation mechanisms. Attribution analysis further indicates that the learned reference reliance remains largely consistent across iterative refinement rounds. Future work can extend this framework beyond density to broader latent object dynamics.

\FloatBarrier

\bibliographystyle{ACM-Reference-Format} 
\bibliography{sample}

\end{document}